\pdfoutput=1
\documentclass[conference]{IEEEtran}

\usepackage[utf8]{inputenc}
\usepackage[T1]{fontenc}
\usepackage{times}
\usepackage[numbers,sort&compress]{natbib}
\usepackage{multicol}
\usepackage{amsmath,amssymb,amsfonts}
\usepackage{booktabs}
\usepackage{graphicx}
\usepackage{microtype}
\usepackage[table]{xcolor}
\usepackage[bookmarks=true,hidelinks]{hyperref}
\usepackage[capitalise,noabbrev]{cleveref}

\usepackage{fancyhdr}
\fancypagestyle{correspondingauthor}{%
  \fancyhf{}
  
  \fancyfoot[L]{\footnotesize$^{*}$\,Corresponding author.}
}

\graphicspath{{generated/figures/}}

\newcommand{\SysZero}{\mbox{Sys0.5}}

\newcommand{\histMat}{H}

\newcommand{\act}{u}
\newcommand{\actSlow}{a_{\text{slow}}}
\newcommand{\chunkSlow}{A_{\text{slow}}}
\newcommand{\chunkHor}{H_{\text{c}}}
\newcommand{\lookWin}{W}
\newcommand{\remSteps}{r}
\newcommand{\pktAge}{\mathrm{age}}
\newcommand{\auth}{\alpha}

\newcommand{\R}{\mathbb{R}}

\definecolor{refgray}{HTML}{64748B}
\definecolor{reftint}{HTML}{F1F5F9}
\definecolor{deltacol}{HTML}{E11D48}
\definecolor{deltatint}{HTML}{FFF1F2}
\definecolor{muteddash}{HTML}{94A3B8}
\newcommand{\rref}[1]{\textcolor{refgray}{\emph{#1}}}
\newcommand{\pgain}[1]{\textcolor{deltacol}{\textbf{#1}}}
\newcommand{\pdash}[1]{\textcolor{muteddash}{#1}}

\hypersetup{
  pdftitle={Sys0.5: Decoupling Action Generation from Physical Execution for Dexterous Manipulation},
  pdfauthor={Junqi Yang and Dongping Chen},
  pdfsubject={Dexterous manipulation}
}
\begin{document}

\title{Sys0.5: Decoupling Action Generation\\from Physical Execution for Dexterous Manipulation}
\author{\IEEEauthorblockN{Junqi Yang$^{1}$\hspace{4em}Dongping Chen$^{*}$}
  \IEEEauthorblockA{$^{1}$Huazhong University of Science and Technology}}
\IEEEoverridecommandlockouts
\IEEEaftertitletext{\vspace{-\baselineskip}}
\maketitle
\thispagestyle{correspondingauthor}

\begin{abstract}
Remote robot APIs can bring general-purpose foundation models to robots with modest onboard compute, but their responses are long and variable, with a median response time of 845~ms in one measured configuration. This timing mismatch is especially consequential in contact-rich dexterous manipulation, where fingertip support and friction can shift within tens of milliseconds, potentially causing an object to slip before the next action chunk arrives. We hypothesize that learning physical execution separately from action generation can improve control, reduce reliance on frequent upstream inference, and preserve the benefits of stronger guidance. To bridge this execution gap between black-box action generation (System~1) and low-level motor control (System~0), we introduce \textbf{\SysZero{}}, a 319k-parameter, model-external sensorimotor executor that treats action chunks as motion guidance and adapts their execution through live proprioceptive feedback. In simulated 16-DoF LEAP Hand reorientation with a state-based PPO surrogate, \SysZero{} improves primary success by 17.6 percentage points over two baselines at 250~ms latency under a matched fixed-stride schedule issuing 45\% fewer upstream requests than arrival-triggered querying. With the executor frozen, success at 1000~ms increases from 2.6\% to 36.3\% across four progressively stronger upstream policy checkpoints. Further experiments reveal zero-shot transfer to unseen object conditions and actuator changes, while broader multi-object training can increase survival yet reduce task success. Together, these findings motivate a path toward independently scalable yet cooperative task and sensorimotor intelligence, where physical interaction remains continuous and benefits from increasingly capable upstream models.
\end{abstract}
\IEEEpeerreviewmaketitle

\section{Introduction}
\label{sec:intro}

\begin{figure*}[t]
    \centering
    \includegraphics[width=\textwidth]{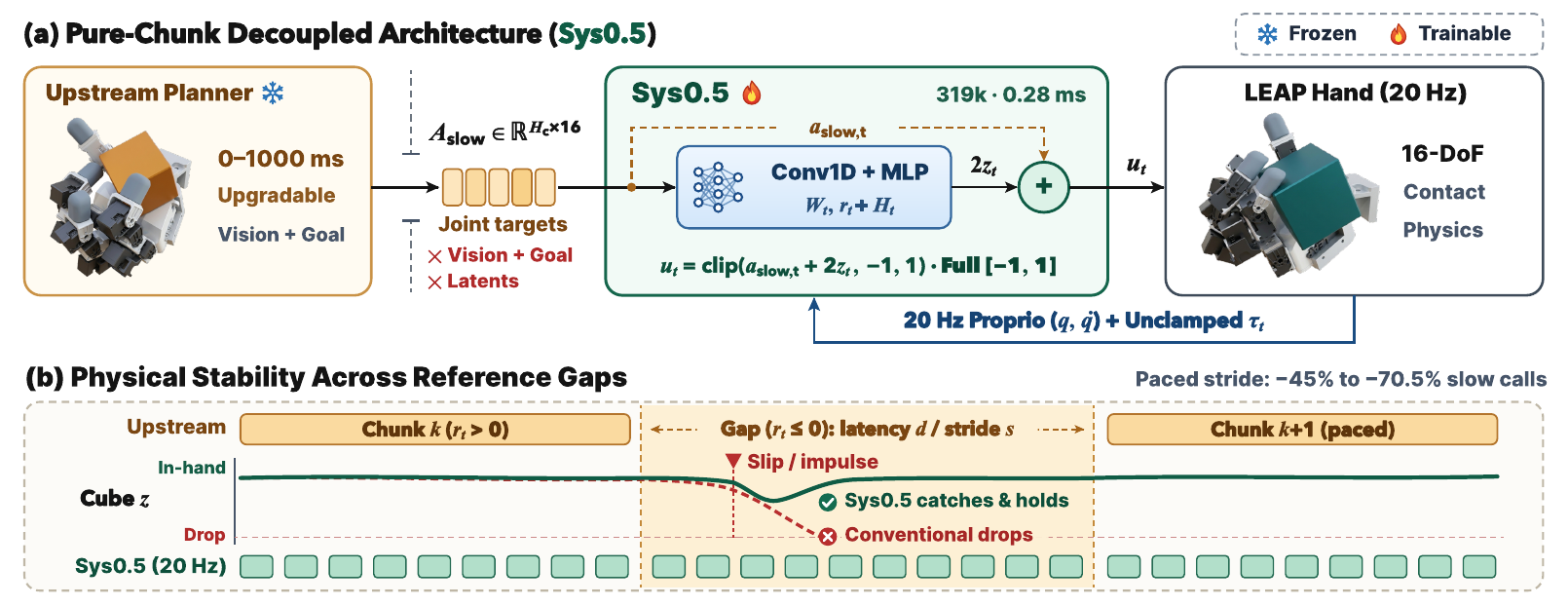}
    \caption{\textbf{Overview of \SysZero{}.} \textbf{(a) Pure-chunk architecture:} a frozen planner emits joint chunks $\chunkSlow$ (no vision, goal, or latents), while \SysZero{} fuses lookahead with $20\text{ Hz}$ proprioception and effort $\tau_t$ over $[-1, 1]^{16}$. \textbf{(b) Gap stability:} $20\text{ Hz}$ feedback catches slips across latency or stride gaps ($\remSteps_t \le 0$).}
    \label{fig:teaser}
\end{figure*}

We envision a future in which affordable, general-purpose robots assist with everyday tasks using only modest onboard computation. Emerging robot APIs could make this possible by serving powerful foundation models remotely. Yet robots relying on remote inference must contend with variable response times. In our measurements, median robot action API response times reach 845~ms, whereas fingertip support and friction can shift within tens of milliseconds. In contact-rich dexterous manipulation, the cost of this mismatch is not merely slower execution: an object may be dropped before the next action chunk arrives, turning a brief delay into task failure or lengthy recovery. Preventing a slip from becoming a drop may require adapting finger coordination rather than more accurately tracking stale joint targets. This highlights an execution gap between action generation and motor control: translating intended motions into adaptive physical behavior.

For vision-language-action (VLA) and related action-generation models, existing approaches improve the timing and alignment of action chunks (\textbf{RTC}~\cite{black2025rtc}, \textbf{TTAC}~\cite{black2025ttac}, \textbf{VLASH}~\cite{tang2025vlash}, \textbf{PACE}~\cite{nie2026pace}) or incorporate rapid tactile and proprioceptive feedback through model-specific pathways (\textbf{RDP}~\cite{xue2025rdp}, $\boldsymbol{\pi}\mathbf{R}^2$~\cite{park2026pir2}, $\mathbf{RT}^2\mathbf{C}$~\cite{ji2026rt2c}). Model-external approaches further demonstrate the value of action correction (\textbf{A2C2}~\cite{sendai2025a2c2}), reusable motor skills (\textbf{DexterityGen}~\cite{yin2025dexteritygen}), and adaptive reference execution for safety (\textbf{VLA-Stem}~\cite{zou2026vlastem}). Cloud--edge frameworks (\textbf{AsyncVLA}~\cite{hirose2026asyncvla}, \textbf{CloudEdgeVLA}~\cite{peng2026cloudedgevla}) handle the longer delays of remote inference by passing remote model features to onboard visual policies. Much of this work refines motion references, but less is known about how execution itself should adapt to uncertain guidance from black-box upstream models. \textbf{\emph{Can a separately trained sensorimotor executor improve physical manipulation while preserving the robot's ability to benefit from increasingly capable upstream policies?}}

We hypothesize that this execution gap can be narrowed by learning to adapt upstream motion references using local feedback. Separating execution from action generation opens complementary paths to improvement: upstream models can draw on large-scale pretraining, diverse embodied task data, and additional reasoning compute, whereas local executors can learn from dense physical interactions. Physical execution could thus improve both through its own learning and through advances in upstream action generation.

To test this hypothesis, we introduce \textbf{\SysZero{}} (\cref{fig:teaser}), a lightweight (319k-parameter), model-external sensorimotor policy bridging action generation (System~1) and low-level motor control (System~0). We deliberately adopt a compact executor to test how much physical execution can improve without modifying the upstream policy or robot hardware. Trained via asymmetric PPO with a frozen upstream policy and randomized reference gaps, \SysZero{} adapts joint-target motion references using live proprioceptive and servo feedback, without access to explicit object goals or upstream model features. When references run out, it continues to stabilize the object until new guidance arrives.

As an initial study, we use simulated 16-DoF LEAP Hand reorientation~\cite{shaw2023leaphand,zakka2025mujocoplayground} with a state-based PPO surrogate to isolate physical execution from visual perception and semantic reasoning. Beyond controlled delays, we replay measured model and API latency traces. Real-robot validation is planned for the next stage.

Within this setting, we test three hypotheses about learned physical execution. We first hypothesize that separately trained sensorimotor execution improves manipulation under delayed, depleted, or noisy references through live physical feedback (\textbf{H1: Independent Execution}). Beyond improving local control, we hypothesize that this capability reduces the need for frequent upstream inference while retaining the benefits of stronger upstream policies (\textbf{H2: Frequency--Capability Decoupling}). Finally, we ask when the executor should intervene: we hypothesize that the benefits of local intervention vary with reference freshness and physical conditions (\textbf{H3: Coordinated Autonomy}).

In summary, our contributions are:
\begin{itemize}
    \item \textbf{A model-external sensorimotor executor.} With only 319k parameters, \SysZero{} receives joint-target chunks and maintains closed-loop control across reference gaps.
    \item \textbf{Robust execution across delays and physical shifts.} Under matched upstream policies and hardware conditions, \SysZero{} outperforms open-loop playback and A2C2-style bounded residual correction on 15 of 16 measured latency traces from locally run robot policies and live cloud APIs replayed in simulation, and transfers zero-shot to unseen physical conditions.
    \item \textbf{Decoupling query frequency from upstream capability.} At 100~ms, switching from arrival-triggered to fixed-stride querying reduces upstream requests by 70.5\% while improving \SysZero{}'s mean success by 13.3~pp across three scenarios. Our primary frozen executor also benefits from stronger upstream policies.
    \item \textbf{Limits of local adaptation.} Diagnostic experiments show that reducing local intervention while references remain available can improve performance at low latency, whereas broader multi-object training can increase survival at the expense of task progress.
\end{itemize}

Together, these findings motivate an architecture in which local execution develops independently through physical interaction, onboard computation is prioritized for time-critical control, and increasingly capable upstream models provide asynchronous guidance.

\section{Related Work}
\label{sec:related}

\textbf{Asynchronous Action Generation.}
\textbf{RTC}~\cite{black2025rtc} and \textbf{TTAC}~\cite{black2025ttac} condition flow policies on committed prefixes without a simulator, while \textbf{VLASH}~\cite{tang2025vlash} projects states kinematically. Adaptive-horizon methods trim chunks via entropy (\textbf{AAC}~\cite{liang2026aac}), variance (\textbf{CA3C}~\cite{li2026ca3c}), or velocity valleys (\textbf{PACE}~\cite{nie2026pace}), excelling under nominal physics but not across depletion or drift.

\textbf{Model-Coupled \& Cloud--Edge Policies.}
\textbf{RDP}~\cite{xue2025rdp} decodes tactile edits from diffusion latents, $\boldsymbol{\pi}\mathbf{R}^2$~\cite{park2026pir2} splits a DiT into visual and $50\text{ Hz}$ proprioceptive streams, and $\mathbf{RT}^2\mathbf{C}$~\cite{ji2026rt2c} pairs a reflexive denoiser with a frozen VLA. For remote inference, \textbf{AsyncVLA}~\cite{hirose2026asyncvla} and \textbf{CloudEdgeVLA}~\cite{peng2026cloudedgevla} pass upstream features to onboard visual policies. Avoiding feature coupling, \SysZero{} uses joint targets so both layers evolve apart.

\textbf{Model-External Executors.}
\textbf{DexterityGen}~\cite{yin2025dexteritygen} pretrains coarse-command controllers and \textbf{HOVER}~\cite{he2025hover} tracks humanoid kinematics. Over VLA chunks, \textbf{VLA-RAIL}~\cite{zhao2025vlarail} smooths references via splines, \textbf{VLA-Stem}~\cite{zou2026vlastem} trains an RL safety executor, \textbf{A2C2}~\cite{sendai2025a2c2} edits active slots ($d{+}e \le H$), and \textbf{SPO}~\cite{nguyen2026spo} brakes without recovering contact. Beyond external control, we study frequency--capability decoupling (\textbf{H2}) and authority (\textbf{H3}).

\section{Method: Model-External \SysZero{}}
\label{sec:method}

\begin{figure*}[t]
    \centering
    \includegraphics[width=\textwidth]{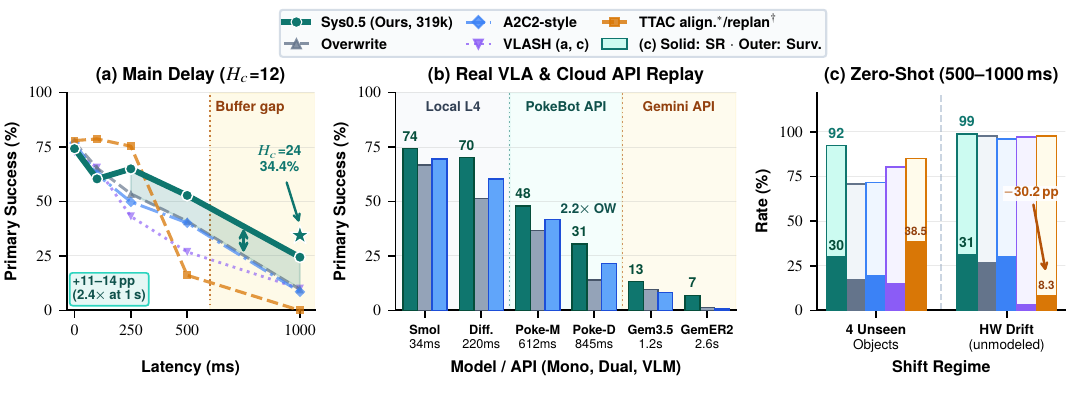}
    \caption{\textbf{Independent execution across synthetic delays, measured model/API latencies, and dynamics shifts (cube-trained \SysZero{}: $120\text{M}$ in a,c; $30\text{M}$ seed $2203$ in b).} \textbf{(a) Main delay:} six-scene mean ($\chunkHor{=}12$) plus zero-retrain $\chunkHor{=}24$ at $1\text{ s}$ (star). \textbf{(b) Real VLA \& cloud API replay (\emph{stride-12}, primary success):} two L4 policies (SmolVLA, Diffusion) and four live cloud APIs (PokeBot mono-cam/dual-arm, Gemini 3.5 Flash-Lite, Robotics-ER 2). \textbf{(c) Zero-shot shift ($500$--$1000\text{ ms}$ mean):} four unseen objects vs.\ unmodeled hardware drift ($0\text{ ms}$ $s{=}12$: $15.6\%$; solid: success, outer: survival).}
    \label{fig:decouple}
\end{figure*}

\cref{fig:teaser}(a) illustrates our decoupled setup for 16-DoF LEAP Hand~\cite{shaw2023leaphand} reorientation at $20\text{ Hz}$ ($\Delta t{=}50\text{ ms}$). To mimic a remote chunk generator, a frozen upstream PPO surrogate steps $\chunkHor \in \{12, 24\}$ ticks from a snapshot in nominal MJX to emit only \textbf{joint-position targets} $\chunkSlow \in \R^{\chunkHor \times 16}$, with \emph{at most one request in flight} under delays up to $1000\text{ ms}$ ($\pm 30\%$ jitter). Passing only joint targets without vision, goal pose, or upstream latents keeps the generator replaceable while isolating what a simple $20\text{ Hz}$ executor achieves without simulator rollouts.

\subsection{Pure Joint-Target Contract and Action Conversion}
\label{sec:method_input}

At each $20\text{ Hz}$ tick, \SysZero{} combines two streams (\cref{fig:teaser}(a)): \emph{live physical feedback} and \emph{timing-aware chunk context}. The feedback stream buffers a $16$-frame ($0.8\text{ s}$) normalized history $\histMat_t = [(\tilde{q}_\tau, \tilde{\dot{q}}_\tau, \tilde{\tau}_\tau, \act_{\tau-1})]_{\tau=t-15}^{t} \in \R^{16 \times 64}$. Since clamped joint torque saturates on ${\sim}70\%$ of steps~\cite{zakka2025mujocoplayground}, we feed \emph{unclamped servo effort} ($\tilde{\tau}_\tau$) to preserve pre-drop cues (\cref{sec:exp_h1}).

Given the latest chunk ($\ell \in \{12, 24\}$, or $0$ initially) and ticks since arrival $c_t \ge 0$, target $\chunkSlow[c_t]$ converts via the LEAP servo law into normalized \emph{servo-delta} $\actSlow{}_{,t} \in [-1,1]^{16}$ when active ($c_t < \ell$) and $\mathbf{0}$ (\emph{hold}) on depletion. To stay horizon-agnostic, a \textbf{12-step lookahead} $\lookWin_t \in \R^{12 \times 16}$ indexes ahead when active, anchors to the final $12$ targets on depletion, or zeros if empty, plus offsets $\lookWin_t - q_t$, remaining steps $\remSteps_t = \ell - c_t$ ($\remSteps_t \le 0$ marks \emph{overdue gaps} in \cref{fig:teaser}(b)), and ticks since snapshot $\pktAge_t$. NaN-masking goal and privileged state verifies invariance.

\subsection{Minimal Architecture and Task-Outcome Learning}
\label{sec:method_arch}

We keep \SysZero{} minimal (\cref{fig:teaser}(a)): a 2-layer dilated causal Conv1D (kernel $4$, dilations $1, 4$) encodes $\histMat_t$, fusing with projected $(\lookWin_t, \lookWin_t - q_t, \actSlow{}_{,t}, \remSteps_t, \pktAge_t)$ and a cursor-index embedding in a 2-layer MLP; with $z_t = \tanh(\mu_\theta(\cdot))$, it outputs
\begin{equation}
    \act_{\text{Sys0.5},t} = \operatorname{clip}\!\big(\actSlow{}_{,t} + 2 z_t,\ -1,\ 1\big),
    \label{eq:action_auth}
\end{equation}
updating joint servo targets directly. Unlike small residual nudges, gain $2$ grants \emph{full authority} over $[-1,1]^{16}$ for slip recovery, adaptive regripping, and stabilization across empty buffers when $\actSlow{}_{,t}{=}\mathbf{0}$ (\cref{fig:teaser}(b)). This $319\text{k}$ actor runs in $0.283\text{ ms}$ p50 / $0.311\text{ ms}$ p95 on A100 (batch size $1$, $50$ warmups) and $0.070\text{ ms}$ p50 / $0.075\text{ ms}$ p95 on M3 CPU.

\textbf{Learning Physical Outcomes Rather Than Tracking.}
Offline BC and online MSE distillation collapse on 16-DoF regripping because imitating nominal targets fails once contacts slip. Instead, we train \SysZero{} via vectorized \textbf{Asymmetric PPO}~\cite{pinto2018asymmetric,schulman2017ppo} across $8{,}192$ MJX envs for $120.1\text{M}$ steps on the native \emph{LeapCubeReorient} reward (goal attainment, object-pose alignment, effort/rate regularization, drop penalty), with \emph{no loss imitating upstream targets} $\chunkSlow$. A train-only Critic observes \emph{privileged state} and is dropped at test time, compelling the goal-free Actor to follow $\chunkSlow$ for progress while stabilizing contact locally. Training randomizes delays ($\le 1000\text{ ms}$), holdoffs ($6$--$36$ ticks), $\chunkHor \in \{12,24\}$, friction, and impulses on a \emph{cube only}, yielding \emph{one frozen checkpoint} reused across main, pacing, and transfer suites.

\subsection{Probing Query Pacing (\textbf{H2}) and Authority (\textbf{H3})}
\label{sec:method_coord}

\textbf{Query Pacing (\textbf{H2}).}
With \SysZero{} frozen, we test whether local persistence cuts query needs by varying minimum stride $s$: with no request in flight and $\ge s$ ticks since the prior query, a new request fires, arrives after delay $d$, and resets $c_t \gets 0$. We compare \emph{arrival-triggered} ($s{=}1$), fixed \emph{stride-12} ($s{=}12$, opening the paced gaps bridged at $20\text{ Hz}$ in \cref{fig:teaser}(b)), and learned zero-vision triggers (drop risk, forecast MSE, action divergence). Main sweeps use $s{=}12$ at $0\text{ ms}$; matched suites compare $s{=}1$ vs.\ $s{=}12$ across $0$--$500\text{ ms}$.

\textbf{Authority Diagnostic (\textbf{H3}, Diagnostic Only).}
Primary \SysZero{} always uses $\act_t = \act_{\text{Sys0.5},t}$. To probe low-latency conservatism without retraining, we scale active slots ($\remSteps_t > 0$) and restore full takeover on depletion:
\begin{equation}
\begin{aligned}
    \act_t &= \operatorname{clip}\!\big((1-\auth_t)\actSlow{}_{,t} + \auth_t\,\act_{\text{Sys0.5},t},\ -1,\ 1\big), \\
    \auth_t &= \auth \text{ if } \remSteps_t > 0, \quad \text{else } 1.0,
\end{aligned}
\label{eq:authority}
\end{equation}
contrasted with pure \textbf{Follow} (holding $\mathbf{0}$ on depletion). We test fixed $\auth \in [0.25, 1.0]$ and a cube-calibrated linear \emph{age rule} mapping transit age $\max(\pktAge_t - c_t, 0)$ at arrival to $[0.25, 0.75]$.

\section{Empirical Results}
\label{sec:experiments}

\begin{table*}[t]
\centering
\caption{Async delay comparison across six scenes ($250$--$1000\text{ ms}$, $90$ trials/scene; SE $\le 5.3\text{ pp}$; $0\text{ ms}$ in note$^\ddagger$). Delay/noisy columns report \textbf{Primary Success (\%)}; \textbf{Async Mean} summarizes \textbf{Succ.}, \textbf{Surv.}, and \textbf{gpm} (bold: best chunked). Gray upper row is an unchunked $20\text{ Hz}$ reference; bottom row shows relative gain ($\Delta$, \%) over best chunked baseline ($8/10$; leads rollout-free $10/10$).}
\label{tab:main_results}
\footnotesize
\renewcommand{\arraystretch}{0.94}
\setlength{\tabcolsep}{3.9pt}
\begin{tabular}{@{}lccc ccc cc cc@{}}
\toprule
 & \multicolumn{3}{c}{\textbf{$\chunkHor{=}12$ Clean Success (\%)}} & \multicolumn{3}{c}{\textbf{$250$--$1000\text{ ms}$ Async Mean}} & \multicolumn{2}{c}{\textbf{$\chunkHor{=}12$ Noisy$^\diamond$ (\%)}} & \multicolumn{2}{c}{\textbf{$1000\text{ ms}$ Depletion}} \\
\cmidrule(lr){2-4} \cmidrule(lr){5-7} \cmidrule(lr){8-9} \cmidrule(l){10-11}
\textbf{Method}$^\ddagger$ & \textbf{250\,ms} & \textbf{500\,ms} & \textbf{1000\,ms} & \textbf{Succ.} & \textbf{Surv.} & \textbf{gpm} & \textbf{500\,ms} & \textbf{1000\,ms} & \textbf{$\chunkHor{=}12$ Surv.} & \textbf{$\chunkHor{=}24$ Succ.$^\dagger$} \\
\midrule
\rowcolor{reftint}
\rref{20\,Hz Delayed Ref. (unchunked)} & \rref{64.1} & \rref{42.8} & \rref{21.3} & \rref{42.7} & \rref{86.2} & \rref{1.51} & \rref{---} & \rref{---} & \rref{83.0} & \rref{---} \\
\midrule
Overwrite (open-loop) & 53.5 & 40.9 & 9.6 & 34.7 & 76.0 & 1.16 & 36.1 & 7.6 & 61.1 & 21.1 \\
A2C2-style PPO~\cite{sendai2025a2c2} & 49.8 & 40.2 & 8.5 & 32.8 & 75.1 & 1.10 & 40.6 & 8.9 & 61.5 & 22.4 \\
VLASH-style (kinem.)~\cite{tang2025vlash} & 43.1 & 26.9 & 10.0 & 26.7 & 83.6 & 0.85 & 29.1 & 10.2 & 76.7 & 14.1 \\
SPO-style (brake)~\cite{nguyen2026spo} & 49.4 & 36.3 & 7.0 & 30.9 & 74.7 & 1.05 & --- & --- & 63.7 & 20.9 \\
TTAC-style (nom.-MJX align.)$^\ast$~\cite{black2025ttac} & \textbf{75.4} & 16.1 & 0.0 & 30.5 & 87.0 & 1.30 & 13.7 & 0.0 & \textbf{87.6} & 11.1 \\
\midrule
\rowcolor{teal!8}
\textbf{\SysZero{} (Ours, frozen $319\text{k}$)} & 65.0 & \textbf{52.8} & \textbf{24.4} & \textbf{47.4} & \textbf{90.7} & \textbf{1.56} & \textbf{55.7} & \textbf{25.2} & 87.0 & \textbf{34.4} \\
\rowcolor{deltatint}
\pgain{Rel.\ $\Delta$ vs.\ Best Baseline$^\S$} & \pdash{---} & \pgain{+29.0\%} & \pgain{+144.4\%} & \pgain{+36.7\%} & \pgain{+4.2\%} & \pgain{+20.6\%} & \pgain{+37.4\%} & \pgain{+147.3\%} & \pdash{---} & \pgain{+53.7\%} \\
\bottomrule
\end{tabular}\\[2pt]
{\scriptsize $^\ddagger$$120\text{M}$ ($3{\times}30\text{M}$ in Table~\ref{tab:probes}); $0\text{ ms}$ ($s{=}12$): $74.3\%$ (\SysZero{}) vs.\ $77.2/76.9/76.7/72.8/78.0\%$ (OW/A2C2/SPO/VLASH/TTAC$^\ast$; Sec.~\ref{sec:exp_h3}). $^\ast$Nom.-MJX truncated to $\max(\chunkHor{-}\lceil d/\Delta t\rceil,0)$. $^\diamond$Noisy ($5\text{ mm}$, $0.06\text{ rad}$, $0$ vel.). $^\dagger$$\chunkHor{=}24$ ($1.2\text{ s}$, $\pm 30\%$). $^\S$Unrounded $(\text{Sys0.5}{-}\text{best})/\text{best}$ (rollout-free: $+21.5\%$ at $250\text{ ms}$, $+13.5\%$ $1\text{ s}$ Surv.).}
\end{table*}

We evaluate in JAX on \emph{LeapCubeReorient}~\cite{zakka2025mujocoplayground}: a frozen $200\text{M}$ PPO expert ($96.9\%$ nominal) supplies delayed chunks across six scenes (\emph{Nominal}, \emph{Low Friction}, \emph{Strong Pulse}, \emph{3\,s Blackout}, \emph{20\% Wrong Dir.}, \emph{180$^\circ$ Flip}; $90$ paired trials), reusing $120\text{M}$ cube-trained \SysZero{} ($30\text{M}$ in probes/traces). We report \textbf{Primary Success} (\textbf{Succ.}; first-goal or post-reconnect/flip), survival (\textbf{Surv.}), and goals/min (\textbf{gpm}).

\textbf{Control Paradigms (\emph{-style} Naming).}
We pair \SysZero{} with \mbox{\emph{-style}} controls (approximations, not exact reproductions): \emph{rollout-free} \textbf{Overwrite}, \textbf{A2C2-style}~\cite{sendai2025a2c2} (matched PPO, slot inputs, $\pm 0.35$ depletion-zeroed bounds), and \textbf{SPO-style}~\cite{nguyen2026spo} (brake); and \emph{predictive/kinematic} \textbf{VLASH-style}~\cite{tang2025vlash} (kinematic) and \textbf{TTAC-style align.$^\ast$}~\cite{black2025ttac} (nom.-MJX truncated to $\max(\chunkHor{-}\lceil d/\Delta t\rceil,0)$). Only the surrogate and predictive controls step MJX.

\subsection{Independent Execution Sustains Contact-Rich Control (\textbf{H1})}
\label{sec:exp_h1}

\textbf{Contact transitions dominate manipulation failure.}
Across $4.31\text{M}$ open-loop steps, low-support regrip windows occupy ${\sim}1/3$ of time yet cause $\mathbf{99.8\%}$ of drops. Matching regrip vs.\ stable holds across orientation-error and speed bins above safe clearance shows impulses inflict $\mathbf{+13.7\text{ pp}}$ more drops during regrip, while $500\text{ ms}$ stale prefixes cut convergence $\mathbf{82.5\%}$ vs.\ $56.5\%$ (binned matching localizes failure without ruling out unobserved covariates).

\textbf{Live execution beats rollout-free baselines across delay and gaps (\cref{tab:main_results}, \cref{fig:decouple}(a)).}
Across $250$--$1000\text{ ms}$, \SysZero{} leads all rollout-free baselines ($\mathbf{47.4\%}$ async mean, $\mathbf{90.7\%}$ surv.), scaling zero-retrain to $\chunkHor{=}24$ at $1\text{ s}$ ($\mathbf{34.4\%}$ clean, $\mathbf{33.5\%}$ noisy). \emph{Boundary:} predictive alignment leads at $0$--$250\text{ ms}$ under nominal physics, yet drops $-20.0\text{ pp}$ in noisy low friction ($500\text{ ms}$, $\chunkHor{=}24$) and collapses as jittered delay approaches $\chunkHor\Delta t$; at $0\text{ ms}$, \SysZero{} shows mild conservatism (\cref{sec:exp_h3}).

\begin{table}[b]
\centering
\caption{H1 probes (top; $30\text{M}$ seed $2203$ ablations; n.s.: CI crosses $0$) and paired L4 controls (bottom: $120\text{M}$ \SysZero{} lead in pp (\pgain{rel.\ \%}) on Async / $250\text{ ms}$ $s{=}12$; $90$ trials, MPC $30^\dagger$).}
\label{tab:probes}
\scriptsize
\renewcommand{\arraystretch}{0.94}
\setlength{\tabcolsep}{2.5pt}
\begin{tabular*}{\columnwidth}{@{\extracolsep{\fill}}lll@{}}
\toprule
\textbf{Probe / Control} & \textbf{Condition} & \textbf{Result (95\% CI / \SysZero{} Lead)} \\
\midrule
Bandwidth & $1\text{ s}$ Fric./Pulse & $\mathbf{+21.1}$ / $\mathbf{+12.2\text{ pp}}$ ($20$ vs.\ $5\text{ Hz}$) \\
Multi-seed & $3{\times}30\text{M}$, $250$--$1000\text{ ms}$ & $60.2 / 49.2 / 16.2\%$ ($\le 3.5$ SD) \\
Budget & $120\text{M}$ vs.\ $30\text{M}$ & $\mathbf{+7.8}$--$\mathbf{9.6\text{ pp}}$; $30\text{M}$ $35\%$ smoother \\
No-Force & $0\text{ ms}$ / high lag & $\mathbf{-6.5\text{ pp}}$ $[-12.0,-0.7]$ / n.s. \\
No-Lookahead & $0\text{ ms}$ / high lag & $\mathbf{-11.1\text{ pp}}$ $[-16.7,-5.0]$ / rough.\ $\uparrow$ \\
\midrule
VLA-RAIL~\cite{zhao2025vlarail} & $20/100\text{ Hz}$ & $\mathbf{+10.2}$--$\mathbf{11.5}$ (\pgain{+30--34\%}) / $\mathbf{+7.6}$--$\mathbf{8.0}$ \\
Compliant Imp. & $0.75\,K_p$ admit. & $\mathbf{+9.9}$ (\pgain{+28\%}) / $\mathbf{+6.5}$ \\
Imped.-MPC$^\dagger$ & $K{=}12,H{=}2$ & $\mathbf{+9.1}$ (\pgain{+26\%}) / $\mathbf{+15.6}$ \\
\bottomrule
\end{tabular*}
\end{table}

\textbf{Closed-loop bandwidth, seed stability, and ablations (\cref{tab:probes}).}
Throttling sensing and control from $20$ to $5\text{ Hz}$ at $1\text{ s}$ sharply degrades Low Friction and Pulse recovery, confirming closed-loop value. Three $30\text{M}$ seeds show tight variance and beat Overwrite and A2C2-style at $500\text{ ms}$ on every seed, while $120\text{M}$ trades smoothness for high-lag recovery. Removing \emph{unclamped servo effort} hurts $0\text{ ms}$ success and pulse survival (high-lag CIs cross zero as $16$-frame history encodes effort); removing $12$-step lookahead hurts $0\text{ ms}$ across scenes and raises roughness before saturating in long gaps.

\textbf{External smoothing, admittance, and MPC (\cref{tab:probes}).}
On L4 (\SysZero{} $45.0\%$ async, $65.2\%$ $s{=}12$), calibrated \textbf{VLA-RAIL}~\cite{zhao2025vlarail} ($20/100\text{ Hz}$) and $0.75\,K_p$ admittance cut roughness $64$--$75\%$ vs.\ Overwrite and match at $250\text{ ms}$ ($58.3$--$62.6\%$ vs.\ $61.3\%$), yet fall to $33.5$--$35.1\%$ async ($67.5$--$71.0\%$ surv.) and dip under $s{=}12$. \textbf{Impedance-MPC} (delayed-pose observer, $30$ seeds) similarly trails ($34.6\%$ vs.\ $43.7\%$) and exceeds $50\text{ ms}$ at $K{=}16,H{=}3$ ($60.7/97.8\text{ ms}$ M3/L4).

\begin{figure*}[t]
    \centering
    \includegraphics[width=\textwidth]{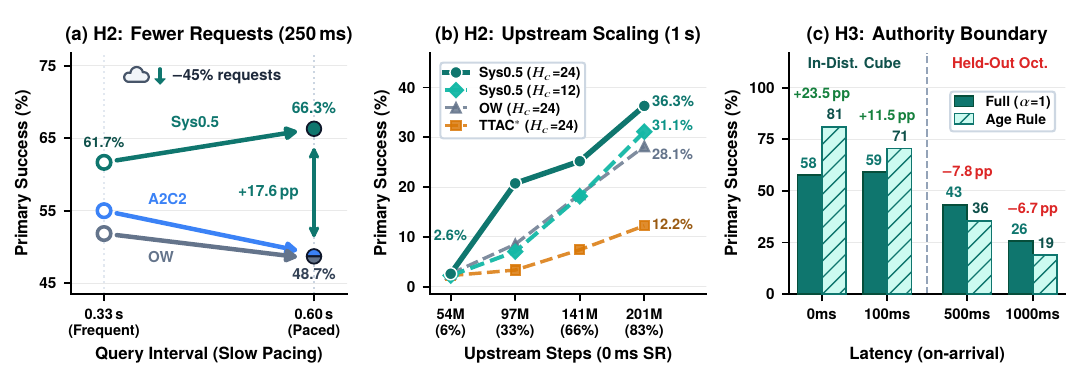}
    \caption{\textbf{Frequency--capability decoupling (H2) and authority boundary (H3).} \textbf{(a) Pacing ($250\text{ ms}$):} frequent (\emph{arrival-triggered}, $0.33\text{ s}$) $\to$ paced (\emph{stride-12}, $0.60\text{ s}$) cuts requests $45\%$ ($+17.6\text{ pp}$ lead). \textbf{(b) Scaling ($1\text{ s}$, 3-scene):} frozen \SysZero{} scales with stronger PPO (OW: Overwrite; TTAC$^\ast$: nom.\ align.). \textbf{(c) Authority (\emph{on-arrival}):} cube \emph{age rule} helps Cube ($n{=}540$) yet trails on Oct.\ ($n{=}90$; Oct.\ CIs cross $0$).}
    \label{fig:coord}
\end{figure*}

\textbf{Operating regimes under measured latency traces (\cref{fig:decouple}(b)).}
Replaying $16$ traces (five A100/L4 policies, six live cloud APIs, five profiles; $4\text{ ms}$--$3.6\text{ s}$) with our PPO surrogate ($30\text{M}$ seed $2203$), \SysZero{} beats Overwrite and A2C2-style on $15/16$ traces (\emph{stride-12} beats Overwrite $16/16$): \emph{fast local} ($<220\text{ ms}$, $50$--$83\%$ fewer calls), \emph{core edge/cloud} ($250$--$1000\text{ ms}$, up to $\mathbf{+24.3\text{ pp}}$), and \emph{$>1\text{ s}$}, where progress stalls yet survival holds $\mathbf{80}$--$\mathbf{88\%}$.

\textbf{Zero-shot transfer splits object shifts vs.\ hardware drift (\cref{fig:decouple}(c)).}
Across four unseen objects (tall prism, flat slab, octagonal prism, $1.62\times$-mass eccentric cube), frozen \SysZero{} beats rollout-free baselines at $250$--$1000\text{ ms}$ ($2.0$--$2.7\times$ at $1\text{ s}$), while \textbf{TTAC-style replan$^\dagger$} (MJX delay rollout) leads on object shifts. Under unmodeled hardware drift ($-35\%$ index/thumb torque, $2\times$ damping, encoder bias), regimes invert: model rollouts (TTAC-style replan$^\dagger$, transfer MJX VLASH-style) drop to $3.3$--$15.6\%$, while \SysZero{} keeps $98.9\%$ survival and leads at $250$--$1000\text{ ms}$ (tying A2C2-style at $500\text{ ms}$; $15.6\%$ vs.\ $26.7\%$ at $0\text{ ms}$).

\subsection{Decoupling Upstream Frequency from Capability (\textbf{H2})}
\label{sec:exp_h2}

\textbf{Independent execution cuts reliance on frequent queries (\cref{fig:coord}(a)).}
Switching symmetrically from \emph{arrival-triggered} to \emph{stride-12} at $250\text{ ms}$ cuts requests $\mathbf{45\%}$ and opens a $\mathbf{+17.6\text{ pp}}$ lead across six scenes, lifting \SysZero{} to $\mathbf{66.3\%}$ while Overwrite and A2C2-style fall to $48.7\%$. At $100\text{ ms}$ across three scenes, \emph{stride-12} cuts requests $\mathbf{70.5\%}$ while lifting \SysZero{} $\mathbf{+13.3\text{ pp}}$ ($72.2\%$); matched pacing holds across $0$--$500\text{ ms}$ (up to $-91.6\%$ at $0\text{ ms}$), while equal-budget anomaly triggers trail fixed stride outside $3\text{ s}$ blackout as \SysZero{} absorbs slips locally.

\textbf{Chunks act as spatial envelopes.}
Under chunk time-shifts, \SysZero{} degrades $5.8\times$ more flatly than Overwrite and resists step shuffling, yet drops under frame-$0$ locking, showing it treats chunks as spatial envelopes, not rigid clocks.

\textbf{Preserved gains from stronger upstream policies (\cref{fig:coord}(b)).}
\emph{Less frequent inference does not mean less reliance on upstream intelligence.} Pairing frozen \SysZero{} with four stronger PPO checkpoints ($54\text{M}$--$201\text{M}$ steps) scales $1\text{ s}$ success from $\mathbf{2.6\%}$ to $\mathbf{36.3\%}$ at $\chunkHor{=}24$, beating Overwrite and TTAC-style alignment across tiers. Under the weakest checkpoint, \SysZero{} stays at $2.2$--$2.6\%$ despite high survival, confirming upstream reliance (cross-VLA transfer remains open).

\subsection{Physical Autonomy Requires Coordinated Authority (\textbf{H3})}
\label{sec:exp_h3}

\textbf{Stability--progress trade-off.}
To test whether broader training aids transfer, we train multi-object \SysZero{}-Generalist from scratch; it lifts survival to $95$--$99\%$ yet drops $500\text{ ms}$ drift success to $11.1\%$ vs.\ $38.9\%$ for cube-trained \SysZero{} (whose higher reward points to an optimization trade-off, not reward hacking). At $0\text{ ms}$, $\auth{=}0.25$ (Eq.~\eqref{eq:authority}) matches throughput and cuts roughness $\mathbf{53\%}$, while full takeover keeps lag recovery.

\textbf{Boundary: staleness alone cannot govern authority (\cref{fig:coord}(c)).}
A cube-calibrated linear \emph{age rule} lifts low-latency Cube across schedules and three $30\text{M}$ seeds ($45$--$55\%$ smoother) and transfers to eccentric cube, yet on held-out octagonal prism at $500$--$1000\text{ ms}$, full \SysZero{} leads ($\mathbf{43.3\%}$ vs.\ $35.6\%$; $\mathbf{25.6\%}$ vs.\ $18.9\%$; CIs cross $0$), suggesting state-dependent authority.

\section{Limitations, Extension Plan, and Conclusion}
\label{sec:conclusion}

\textbf{Limitations and Scope.}
\SysZero{} is evaluated in simulated LEAP Hand reorientation with a frozen PPO surrogate, beating principal rollout-free comparators on $15/16$ replayed latency traces rather than live robot--API loops. Cube-trained \SysZero{} ($120\text{M}$ single seed; $3{\times}30\text{M}$ in \cref{tab:probes}) transfers zero-shot across unseen objects and drift, whereas multi-object training exposes a stability--progress trade-off. Moreover, \mbox{\emph{-style}} baselines approximate prior methods, query cuts measure request frequency rather than VLA compute, and timings are not embedded benchmarks. Finally, authority blending is diagnostic, reward sensitivity is untested, and goal-free control cannot switch tasks during silence.

\textbf{Extension Plan.}
Next, we will \emph{(1)} integrate visual/VLA policies via joint targets and compare faithful \textbf{RTC}~\cite{black2025rtc}, \textbf{TTAC}~\cite{black2025ttac}, and \textbf{A2C2}~\cite{sendai2025a2c2} alongside hierarchical and force-aware controllers at matched latency and query budgets; \emph{(2)} build reusable execution across objects, dynamics, and tasks, studying progress-aware curricula, chunk-intent inference, learned authority, and decoupled vs.\ joint scaling as upstream policies strengthen; and \emph{(3)} validate \SysZero{} on a physical LEAP Hand under variable latency and contact disturbances.

\textbf{Conclusion.}
\emph{Decoupling computation is a means, not the end.} These gains from a compact executor identify physical execution as an underexplored learning dimension. \SysZero{} shows that local competence can grow through physical interaction while benefiting from stronger upstream guidance, motivating sensorimotor capabilities that scale independently yet cooperate with task-level intelligence.

\clearpage
\bibliographystyle{plainnat}
{\raggedbottom\interlinepenalty=10000
\bibliography{bib/refs}}

\begin{thebibliography}{30}
\providecommand{\natexlab}[1]{#1}
\providecommand{\url}[1]{\texttt{#1}}
\expandafter\ifx\csname urlstyle\endcsname\relax
  \providecommand{\doi}[1]{doi: #1}\else
  \providecommand{\doi}{doi: \begingroup \urlstyle{rm}\Url}\fi

\bibitem[Black et~al.(2025{\natexlab{a}})Black, Galliker, and
  Levine]{black2025rtc}
Kevin Black, Manuel~Y. Galliker, and Sergey Levine.
\newblock Real-time execution of action chunking flow policies.
\newblock \emph{arXiv preprint arXiv:2506.07339}, 2025{\natexlab{a}}.

\bibitem[Black et~al.(2025{\natexlab{b}})Black, Ren, Equi, and
  Levine]{black2025ttac}
Kevin Black, Allen~Z. Ren, Michael Equi, and Sergey Levine.
\newblock Training-time action conditioning for efficient real-time chunking.
\newblock \emph{arXiv preprint arXiv:2512.05964}, 2025{\natexlab{b}}.

\bibitem[Chi et~al.(2023)Chi, Feng, Du, Xu, Cousineau, Burchfiel, and
  Song]{chi2023diffusion}
Cheng Chi, Siyuan Feng, Yilun Du, Zhenjia Xu, Eric Cousineau, Benjamin~CM
  Burchfiel, and Shuran Song.
\newblock Diffusion policy: Visuomotor policy learning via action diffusion.
\newblock In \emph{Robotics: Science and Systems}, 2023.
\newblock \doi{10.15607/RSS.2023.XIX.026}.

\bibitem[Handa et~al.(2022)Handa, Allshire, Makoviychuk, Petrenko, Singh, Liu,
  Makoviichuk, Van~Wyk, Zhurkevich, Sundaralingam, Narang, Lafleche, Fox, and
  State]{handa2022dextreme}
Ankur Handa, Arthur Allshire, Viktor Makoviychuk, Aleksei Petrenko, Ritvik
  Singh, Jingzhou Liu, Denys Makoviichuk, Karl Van~Wyk, Alexander Zhurkevich,
  Balakumar Sundaralingam, Yashraj Narang, Jean-Francois Lafleche, Dieter Fox,
  and Gavriel State.
\newblock {DeXtreme}: Transfer of agile in-hand manipulation from simulation to
  reality.
\newblock \emph{arXiv preprint arXiv:2210.13702}, 2022.

\bibitem[He et~al.(2025)He, Xiao, Lin, Luo, Xu, Jiang, Kautz, Liu, Shi, Wang,
  Fan, and Zhu]{he2025hover}
Tairan He, Wenli Xiao, Toru Lin, Zhengyi Luo, Zhenjia Xu, Zhenyu Jiang, Jan
  Kautz, Changliu Liu, Guanya Shi, Xiaolong Wang, Linxi Fan, and Yuke Zhu.
\newblock {HOVER}: Versatile neural whole-body controller for humanoid robots.
\newblock In \emph{IEEE International Conference on Robotics and Automation
  (ICRA)}, 2025.

\bibitem[Hirose et~al.(2026)Hirose, Glossop, Shah, and
  Levine]{hirose2026asyncvla}
Noriaki Hirose, Catherine Glossop, Dhruv Shah, and Sergey Levine.
\newblock {AsyncVLA}: An asynchronous {VLA} for fast and robust navigation on
  the edge.
\newblock \emph{arXiv preprint arXiv:2602.13476}, 2026.

\bibitem[Hogan(1985)]{hogan1985impedance}
Neville Hogan.
\newblock Impedance control: An approach to manipulation: Part {I}---theory.
\newblock \emph{Journal of Dynamic Systems, Measurement, and Control},
  107\penalty0 (1):\penalty0 1--7, 1985.
\newblock \doi{10.1115/1.3140702}.

\bibitem[Ji et~al.(2026)Ji, Tang, Xing, Huang, Lu, Zhang, and Yu]{ji2026rt2c}
Xingyu Ji, Tutian Tang, Wanli Xing, Wensi Huang, Cewu Lu, Kaifeng Zhang, and
  Qiaojun Yu.
\newblock Closing the tactile feedback loop in real-time chunking for dexterous
  manipulation.
\newblock \emph{arXiv preprint arXiv:2611.38170}, 2026.

\bibitem[Johannink et~al.(2019)Johannink, Bahl, Nair, Luo, Kumar, Loskyll,
  Aparicio~Ojea, Solowjow, and Levine]{johannink2019residual}
Tobias Johannink, Shikhar Bahl, Ashvin Nair, Jianlan Luo, Avinash Kumar,
  Matthias Loskyll, Juan Aparicio~Ojea, Eugen Solowjow, and Sergey Levine.
\newblock Residual reinforcement learning for robot control.
\newblock In \emph{IEEE International Conference on Robotics and Automation},
  2019.
\newblock \doi{10.1109/ICRA.2019.8794127}.

\bibitem[Li et~al.(2026)Li, Wang, Huang, Yang, Sheng, Shi, Xu, Zhou, Li, Lu,
  and Zheng]{li2026ca3c}
Yuyan Li, Yujia Wang, Yusong Huang, Junjie Yang, Yanggang Sheng, Ziyi Shi,
  Wenpeng Xu, Xiaoyang Zhou, Haoang Li, Hongliang Lu, and Xinhu Zheng.
\newblock Commit while futures agree: Consequence-aware adaptive action
  chunking for robot manipulation.
\newblock \emph{arXiv preprint arXiv:2610.07949}, 2026.

\bibitem[Liang et~al.(2026)Liang, Wang, Wang, Wang, Peng, Chen, Chua, and
  Vadakkepat]{liang2026aac}
Yuanchang Liang, Xiaobo Wang, Kai Wang, Shuo Wang, Xiaojiang Peng, Haoyu Chen,
  David Kim~Huat Chua, and Prahlad Vadakkepat.
\newblock Adaptive action chunking at inference-time for vision-language-action
  models.
\newblock \emph{arXiv preprint arXiv:2604.04161}, 2026.

\bibitem[Nguyen et~al.(2026)Nguyen, Jin, Pokorny, and Elmroth]{nguyen2026spo}
Chanh Nguyen, Shutong Jin, Florian~T. Pokorny, and Erik Elmroth.
\newblock Speculative policy orchestration: A latency-resilient framework for
  cloud-robotic manipulation.
\newblock \emph{arXiv preprint arXiv:2603.19418}, 2026.

\bibitem[Nie et~al.(2026)Nie, Li, Liu, Lao, Zhang, Zhang, and
  Huang]{nie2026pace}
Junnan Nie, Jiayi Li, Chenghao Liu, Junyi Lao, Jiachen Zhang, Tianle Zhang, and
  Songfang Huang.
\newblock {PACE}: Phase-aware chunk execution for robot policies with action
  chunking.
\newblock In \emph{Advances in Neural Information Processing Systems
  (NeurIPS)}, 2026.

\bibitem[{OpenAI} et~al.(2018){OpenAI}, Andrychowicz, Baker, Chociej,
  Jozefowicz, McGrew, Pachocki, Petron, Plappert, Powell, Ray, Schneider,
  Sidor, Tobin, Welinder, Weng, and Zaremba]{openai2018inhand}
{OpenAI}, Marcin Andrychowicz, Bowen Baker, Maciek Chociej, Rafal Jozefowicz,
  Bob McGrew, Jakub Pachocki, Arthur Petron, Matthias Plappert, Glenn Powell,
  Alex Ray, Jonas Schneider, Szymon Sidor, Josh Tobin, Peter Welinder, Lilian
  Weng, and Wojciech Zaremba.
\newblock Learning dexterous in-hand manipulation.
\newblock \emph{arXiv preprint arXiv:1808.00177}, 2018.

\bibitem[Park and Tulsiani(2026)]{park2026pir2}
Sungjae Park and Shubham Tulsiani.
\newblock {$\boldsymbol{\pi}\mathbf{R}^2$}: Reactive real-time flow policies.
\newblock \emph{arXiv preprint arXiv:2607.26055}, 2026.

\bibitem[Peng et~al.(2026)Peng, Ma, Wang, Wang, and Ma]{peng2026cloudedgevla}
Daojie Peng, Fulong Ma, Bingtao Wang, Sheng Wang, and Jun Ma.
\newblock Latency-tolerant cloud-edge collaborative vision-language-action
  models via emergent representational specialization.
\newblock \emph{arXiv preprint arXiv:2608.00569}, 2026.

\bibitem[Pinto et~al.(2018)Pinto, Andrychowicz, Welinder, Zaremba, and
  Abbeel]{pinto2018asymmetric}
Lerrel Pinto, Marcin Andrychowicz, Peter Welinder, Wojciech Zaremba, and Pieter
  Abbeel.
\newblock Asymmetric actor critic for image-based robot learning.
\newblock In \emph{Robotics: Science and Systems (RSS)}, 2018.

\bibitem[Qi et~al.(2023)Qi, Kumar, Calandra, Ma, and Malik]{qi2023rotation}
Haozhi Qi, Ashish Kumar, Roberto Calandra, Yi~Ma, and Jitendra Malik.
\newblock In-hand object rotation via rapid motor adaptation.
\newblock In \emph{Proceedings of the 6th Conference on Robot Learning}, volume
  205, pages 1722--1732. PMLR, 2023.
\newblock URL \url{https://proceedings.mlr.press/v205/qi23a.html}.

\bibitem[Schulman et~al.(2017)Schulman, Wolski, Dhariwal, Radford, and
  Klimov]{schulman2017ppo}
John Schulman, Filip Wolski, Prafulla Dhariwal, Alec Radford, and Oleg Klimov.
\newblock Proximal policy optimization algorithms.
\newblock \emph{arXiv preprint arXiv:1707.06347}, 2017.

\bibitem[Sendai et~al.(2025)Sendai, Alvarez, Matsushima, Matsuo, and
  Iwasawa]{sendai2025a2c2}
Kohei Sendai, Maxime Alvarez, Tatsuya Matsushima, Yutaka Matsuo, and Yusuke
  Iwasawa.
\newblock Leave no observation behind: Real-time correction for {VLA} action
  chunks.
\newblock \emph{arXiv preprint arXiv:2509.23224}, 2025.

\bibitem[Shaw et~al.(2023)Shaw, Agarwal, and Pathak]{shaw2023leaphand}
Kenneth Shaw, Ananye Agarwal, and Deepak Pathak.
\newblock {LEAP} {Hand}: Low-cost, efficient, and anthropomorphic hand for
  robot learning.
\newblock In \emph{Robotics: Science and Systems (RSS)}, 2023.

\bibitem[Tang et~al.(2025)Tang, Sun, Zhao, Yang, Lin, Zhang, Hou, Lu, Liu, and
  Han]{tang2025vlash}
Jiaming Tang, Yufei Sun, Yilong Zhao, Shang Yang, Yujun Lin, Zhuoyang Zhang,
  James Hou, Yao Lu, Zhijian Liu, and Song Han.
\newblock {VLASH}: Real-time {VLAs} via future-state-aware asynchronous
  inference.
\newblock \emph{arXiv preprint arXiv:2512.01031}, 2025.

\bibitem[Williams et~al.(2017)Williams, Drews, Goldfain, Rehg, and
  Theodorou]{williams2017mppi}
Grady Williams, Paul Drews, Brian Goldfain, James~M. Rehg, and Evangelos~A.
  Theodorou.
\newblock Information theoretic model predictive control: Theory and
  applications to autonomous driving.
\newblock \emph{arXiv preprint arXiv:1707.02342}, 2017.

\bibitem[Xue et~al.(2025)Xue, Ren, Chen, Zhang, Fang, Gu, Xu, and
  Lu]{xue2025rdp}
Han Xue, Jieji Ren, Wendi Chen, Gu~Zhang, Yuan Fang, Guoying Gu, Huazhe Xu, and
  Cewu Lu.
\newblock Reactive diffusion policy: Slow-fast visual-tactile policy learning
  for contact-rich manipulation.
\newblock In \emph{Robotics: Science and Systems (RSS)}, 2025.

\bibitem[Yang et~al.(2025)Yang, Lu, Church, Lin, Ford, Li, Psomopoulou, Barton,
  and Lepora]{yang2025anyrotate}
Max Yang, Chenghua Lu, Alex Church, Yijiong Lin, Christopher~J. Ford, Haoran
  Li, Efi Psomopoulou, David A.~W. Barton, and Nathan~F. Lepora.
\newblock {AnyRotate}: Gravity-invariant in-hand object rotation with
  sim-to-real touch.
\newblock In \emph{Proceedings of the 8th Conference on Robot Learning}, volume
  270, pages 4727--4747. PMLR, 2025.
\newblock URL \url{https://proceedings.mlr.press/v270/yang25c.html}.

\bibitem[Yin et~al.(2025)Yin, Wang, Pineda, Hogan, Bodduluri, Sharma,
  Lancaster, Prasad, Kalakrishnan, Malik, Lambeta, Wu, Abbeel, and
  Mukadam]{yin2025dexteritygen}
Zhao-Heng Yin, Changhao Wang, Luis Pineda, Francois Hogan, Krishna Bodduluri,
  Akash Sharma, Patrick Lancaster, Ishita Prasad, Mrinal Kalakrishnan, Jitendra
  Malik, Mike Lambeta, Tingfan Wu, Pieter Abbeel, and Mustafa Mukadam.
\newblock {DexterityGen}: Foundation controller for unprecedented dexterity.
\newblock \emph{arXiv preprint arXiv:2502.04307}, 2025.

\bibitem[Zakka et~al.(2025)Zakka, Tabanpour, Liao, Haiderbhai, Holt, Luo,
  Allshire, Frey, Sreenath, Kahrs, Sferrazza, Tassa, and
  Abbeel]{zakka2025mujocoplayground}
Kevin Zakka, Baruch Tabanpour, Qiayuan Liao, Mustafa Haiderbhai, Samuel Holt,
  Jing~Yuan Luo, Arthur Allshire, Erik Frey, Koushil Sreenath, Lueder~A. Kahrs,
  Carmelo Sferrazza, Yuval Tassa, and Pieter Abbeel.
\newblock {MuJoCo} {Playground}.
\newblock \emph{arXiv preprint arXiv:2502.08844}, 2025.

\bibitem[Zhao et~al.(2023)Zhao, Kumar, Levine, and Finn]{zhao2023act}
Tony~Z. Zhao, Vikash Kumar, Sergey Levine, and Chelsea Finn.
\newblock Learning fine-grained bimanual manipulation with low-cost hardware.
\newblock In \emph{Robotics: Science and Systems}, 2023.
\newblock \doi{10.15607/RSS.2023.XIX.016}.

\bibitem[Zhao et~al.(2025)Zhao, Zhao, Cheng, Yao, Wen, and
  Gao]{zhao2025vlarail}
Yongsheng Zhao, Lei Zhao, Baoping Cheng, Gongxin Yao, Xuanzhang Wen, and Han
  Gao.
\newblock {VLA-RAIL}: A real-time asynchronous inference linker for {VLA}
  models and robots.
\newblock \emph{arXiv preprint arXiv:2512.24673}, 2025.

\bibitem[Zou et~al.(2026)Zou, Yu, Li, Lin, Ye, Geng, Yu, Zhang, and
  Ji]{zou2026vlastem}
Bojun Zou, Wenhao Yu, Jiaohao Li, Jiaxuan Lin, Guanting Ye, Haohan Geng, Weihao
  Yu, Yanyong Zhang, and Jianmin Ji.
\newblock {VLA-Stem}: A lightweight safety mechanism for vision-language-action
  models via reinforcement learning.
\newblock \emph{arXiv preprint arXiv:2610.37378}, 2026.

\end{thebibliography}

\clearpage
\appendices
\section{Reproducing the Executor and Evaluation}
\label{app:implementation}

\subsection{From a delayed packet to a motor command}

Two clocks determine what the hand knows. At the instant a chunk arrives, its first joint target becomes available to the executor. Its cursor $c_t$ starts at zero, even if several control ticks have elapsed since the upstream snapshot. For example, a packet captured five ticks before delivery has age five and cursor zero on arrival. Three ticks later its age is eight and its cursor is three. The difference measures transit delay; the cursor determines which target to execute. A $12$-target packet supplies $0.6$\,s of reference at $20$\,Hz. If the next packet arrives after that window, the hand must execute at least one tick without a fresh target.

For an active slot, the motor interface subtracts the current servo \emph{setpoint} from the requested joint position, divides by the product of the action scale and servo smoothing coefficient, and clips to $[-1,1]$. This distinction matters during contact: a finger can lag its commanded position. The history records the measured position, velocity, actuator effort, and preceding action. At reset, the position, velocity, and effort are repeated across the history window, with zero previous action. The input divides the three measured quantities by $1.5$, $12$, and $1.5$, respectively. The target positions and their offsets from the measured joints are expressed in radians and divided by $\pi$ before projection, while the remaining-step count $r_t$ and snapshot age $\pktAge_t$ are divided by $12$ and clipped to $[-4,2]$ and $[-1,4]$, respectively. Unit tests inject $\mathrm{NaN}$ values into the task goal orientation and all privileged object-state fields to verify strict goal- and privilege-invariance of the actor output.

Near the end of a chunk, the lookahead repeats its final target to fill the window. Once the cursor passes the last slot, the window presents the final 12 targets of the delivered chunk, while the nominal action becomes zero. Before the first delivery the target window is zero. Thus the actor can condition a corrective action on the last commanded motion during a gap. A change in the task goal first reaches the actor through a subsequent chunk.

\subsection{Training settings and independent seeds}

The cube-trained actor has $319{,}152$ parameters. The two temporal convolutions have 64 channels each. A 384-unit projection of the final convolutional time step joins a 128-unit chunk representation and a 16-dimensional slot embedding; a 384-unit hidden layer precedes the joint outputs. Training uses Adam with learning rate $3\times10^{-4}$, global gradient-norm clipping at $1.0$, a PPO clip of $0.2$, discount $0.99$, GAE parameter $0.95$, and entropy coefficient $0.01$. Each update uses 24 ticks from each of 8,192 environments, with four epochs over 32 minibatches. The main run uses training seed 1107.

For each training request the nominal delay is zero with probability $0.3$; otherwise it is sampled uniformly up to $1000$\,ms before jitter is applied. Independently, with probability $0.4$ the scheduler adds a holdoff of 6--36 ticks. Varying this wait lets the actor experience both delayed arrivals and continued operation after a chunk runs out. During evaluation a fixed stride sets a minimum interval between requests. A stride of 12 permits a new request every $0.6$\,s at the earliest; a packet already in flight can extend that interval.

\begin{table}[!ht]
\centering
\caption{Primary success (\%) for independently trained executors. The three middle seed columns use 30M training steps. The final column reuses seed 1107 at 120M steps.}
\label{tab:app_seeds}
\footnotesize
\setlength{\tabcolsep}{3pt}
\begin{tabular*}{\columnwidth}{@{\extracolsep{\fill}}lrrrrr@{}}
\toprule
& \multicolumn{4}{c}{30M training steps} & 120M \\
\cmidrule(lr){2-5}
Delay (ms) & 1107 & 2203 & 3307 & Mean $\pm$ SD & 1107 \\
\midrule
0 & 53.1 & 51.5 & 66.7 & $57.1\pm 8.3$ & 57.6 \\
100$^*$ & 76.3 & 73.7 & 74.4 & $74.8\pm 1.3$ & 71.1 \\
250 & 57.2 & 59.4 & 63.9 & $60.2\pm 3.4$ & 65.2 \\
500 & 46.7 & 47.8 & 53.1 & $49.2\pm 3.5$ & 54.4 \\
1000 & 12.6 & 18.1 & 17.8 & $16.2\pm 3.1$ & 22.2 \\
\bottomrule
\end{tabular*}

\par\smallskip
\begin{minipage}{\columnwidth}\footnotesize
$^*$100\,ms uses stride 12 on Nominal, Low Friction, and Strong Pulse. All other rows use arrival-triggered requests on all six scenes. SD is the sample standard deviation across the three training seeds.
\end{minipage}
\end{table}

\Cref{tab:app_seeds} separates the effect of training budget from variation across training seeds. At $500$\,ms, for example, the three 30M runs span $46.7$--$53.1\%$. For seed 1107, the 30M and 120M runs score $46.7\%$ and $54.4\%$, respectively. Only this seed was evaluated at both budgets. Both input ablations in \cref{tab:probes} use seed 2203 and 30M steps. The force ablation zeros the actuator-effort channels visible to the actor. The lookahead ablation repeats a single target in every lookahead slot, preserving the last target after depletion. The simulator and privileged critic inputs are the same across these ablations.

\subsection{What counts as a successful trial}

A trial runs for up to 500 control ticks (25\,s). A goal is reached when orientation error falls below $0.1$\,rad while the episode is live. Nominal, Low Friction, Strong Pulse, and Wrong Direction count a trial once if it reaches any goal. In Wrong Direction, each request has a $0.2$ probability of presenting the upstream planner with a corrupted target; scoring uses the actual goal. Low Friction samples the friction coefficient in $[0.12,0.22]$. Strong Pulse applies an external disturbance lasting 3--6 ticks, starting between ticks 65 and 135, with force magnitude $4.5$--$8.5$\,N and torque magnitude $0.08$--$0.18$\,N\,m.

The two recovery scenes change the scoring window. Blackout disables requests on ticks 100--159 and requires a goal from tick 160 onward. Goal Flip rotates the goal by $180^\circ$ at tick 150 and counts arrivals at a goal from that tick onward. Earlier successes cannot mask a failure to recover. Survival measures whether an episode lasts to the end. Goals per minute counts all completed goals per minute of live simulation time, so an executor can keep the object in hand and still make little progress.

\clearpage
\section{Paired Controller Comparisons and Latency}
\label{app:controls}

\subsection{Which information reaches each controller?}

The smoothing control fits a polynomial to each delivered joint trajectory and joins the new segment to the reference already in progress~\cite{zhao2025vlarail}. Calibration selected a cubic fit with a four-tick transition at $20$\,Hz and a quartic fit with a two-tick transition for the $100$\,Hz version. The latter streams five reference updates per $50$\,ms control tick. Both versions use the same upstream request schedule and delay model.

The compliant controller adds joint-level feedback to the $20$\,Hz reference. In the tradition of impedance control~\cite{hogan1985impedance}, this tests whether yielding on contact is sufficient to keep a grasp. For smoothed target $q_{\rm ref}$, measured velocity $\dot q$, and signed effort $\tau$, the implemented admittance target is
\[
q_{\rm ref}-0.05\,\mathrm{sign}(\tau)\max(|\tau|-0.12,0)-0.005\,\dot q .
\]
The adjustment acts coordinatewise, with position gain set to $75\%$ of its nominal value. The deadband leaves the effort term inactive at small loads.

The MPC control samples candidate commands using a path-integral update~\cite{williams2017mppi}. Its observer receives a delayed snapshot of object pose and linear and angular velocity, replays the commands issued during transit, and corrects the hand state from current proprioception. It then evaluates candidates in nominal MJX. This comparator has access to a dynamics model and delayed object data. The learned executor receives joint targets and hand measurements. Calibration trials were disjoint from the trials used to score either approach.

\subsection{Success differences and faithful offline A2C2 ablation}

\begin{table}[!ht]
\centering
\caption{Paired primary-success differences in percentage points, \SysZero{} minus comparator, with archived 95\% bootstrap intervals. Paced denotes stride 12. The other rows use arrival-triggered requests.}
\label{tab:app_paired}
\footnotesize
\setlength{\tabcolsep}{2pt}
\begin{tabular*}{\columnwidth}{@{\extracolsep{\fill}}lcc@{}}
\toprule
\textbf{Delay (ms)} & \textbf{RAIL, 20 Hz} & \textbf{RAIL, 100 Hz} \\
\midrule
250 & $+1.5 \, [-4.1, +7.2]$ & $+3.0 \, [-2.6, +8.3]$ \\
500 & $+17.8 \, [+12.8, +22.8]$ & $+13.5 \, [+8.3, +18.9]$ \\
1000 & $+15.2 \, [+11.1, +19.3]$ & $+14.3 \, [+10.4, +18.3]$ \\
250, paced & $+8.0 \, [+3.1, +13.1]$ & $+7.6 \, [+2.2, +12.8]$ \\
\addlinespace[3pt]
\textbf{Delay (ms)} & \textbf{Admittance} & \textbf{Impedance-MPC} \\
\midrule
250 & $-1.3 \, [-6.5, +3.9]$ & $+3.9 \, [-5.6, +13.3]$ \\
500 & $+14.1 \, [+8.5, +19.6]$ & $+11.1 \, [+1.1, +20.6]$ \\
1000 & $+17.0 \, [+13.1, +21.1]$ & $+12.2 \, [+6.1, +18.9]$ \\
250, paced & $+6.5 \, [+1.3, +11.5]$ & $+15.6 \, [+6.7, +24.4]$ \\
\bottomrule
\end{tabular*}

\end{table}

\Cref{tab:app_paired} expands the L4 comparison in \cref{tab:probes}. Controllers are paired on scene and trial ID. Each delay includes six scenes and 90 trials per scene for RAIL and admittance. MPC uses a shared subset of 30 trials per scene, and its difference uses only the matching \SysZero{} trials. This is why subtracting the MPC success rate from the full 90-trial \SysZero{} mean need not recover the paired difference. The intervals use 5,000 paired bootstrap resamples of evaluation outcomes and describe uncertainty for the frozen policies. Training-seed variability is reported separately in \cref{tab:app_seeds}.

At $250$\,ms with arrival-triggered requests, all four intervals include zero. At the same delay with stride 12, each lower bound lies above zero. These rows compare controllers at a given request schedule. The effect of changing the schedule \emph{within} one controller is a different comparison. In the six-scene pacing experiment of \cref{fig:coord}(a), \SysZero{} rises from $61.7\%$ to $66.3\%$ ($+4.6$ percentage points, $95\%$ CI $[-0.2,+9.3]$). Its $+17.6$-point advantage there compares \SysZero{} with the baselines \emph{after all use stride 12}.

\textbf{Faithful offline A2C2 verification.}
In \cref{tab:main_results}, A2C2-style uses matched PPO with a $\pm 0.35$ active-slot bound. On the paired L4 suite, unbounded offline BC A2C2~\cite{sendai2025a2c2} drops to $20.4\%$ async mean ($25.6/24.3/11.3\%$ at $250/500/1000$\,ms; \SysZero{} leads $+35.7\,[+30.4,+41.1]$, $+26.9\,[+21.8,+31.9]$, and $+11.3\,[+7.0,+15.6]$\,pp, and $65.2\%$ vs.\ $25.7\%$ at $250$\,ms stride-12; cruise yields $21.4\%$). Adding the $\pm 0.35$ bound lifts offline BC to $34.6\%$ ($78.3\%$ survival), confirming that our bounded PPO comparator strengthens the baseline.

\subsection{Single-tick latency and the planning budget}

\begin{table}[!ht]
\centering
\caption{Single-tick computation time, p50 / p95 (ms), for one active 12-slot packet. The control period is 50\,ms.}
\label{tab:app_latency}
\footnotesize
\begin{tabular*}{\columnwidth}{@{\extracolsep{\fill}}lrr@{}}
\toprule
Controller & Apple M3 CPU & NVIDIA L4 GPU \\
\midrule
RAIL, 20 Hz & 0.014 / 0.018 & 0.107 / 0.119 \\
Admittance & 0.015 / 0.018 & 0.096 / 0.117 \\
\SysZero{} & 0.095 / 0.118 & 0.271 / 0.297 \\
RAIL, 100 Hz & 2.558 / 4.305 & 15.963 / 16.854 \\
Impedance-MPC & 60.700 / 64.680 & 97.764 / 100.168 \\
\bottomrule
\end{tabular*}

\end{table}

For \cref{tab:app_latency}, each controller ran 50 warmups and 200 synchronized calls at batch size one. MPC timing uses a clean packet five ticks after its snapshot (five-action replay, hand-state correction, candidate search, observer advance); active-slot controllers evaluate one 12-slot packet at cursor zero, and $100$\,Hz RAIL includes five physics substeps. \Cref{sec:method} reports bare actor inference on Apple M3 CPU ($0.070 / 0.075$\,ms, 500 calls), whereas \cref{tab:app_latency} times the full per-tick \SysZero{} wrapper ($0.095 / 0.118$\,ms: servo conversion, lookahead assembly, actor, and clip). CPU runs preceded calibration; GPU runs used locked parameters. Upstream policy and network transit incur separate costs.

Success evaluation used 12 MPC candidates and a two-tick horizon, whereas timing used 16 candidates and three ticks ($121.4\%$ of the 50\,ms period on M3 and $195.5\%$ on L4, vs.\ $0.19\%$ and $0.54\%$ for \SysZero{}), so \cref{tab:app_latency} does not directly time the smaller search.

\begin{table*}[t]
\centering
\caption{Full 16-trace latency replay across Nominal, Low Friction, and Strong Pulse (48 episodes/scene, $30\text{M}$ seed $2203$ \SysZero{}). Columns report primary success / survival (\%) except \SysZero{} (arr.) primary success (\%) and relative slow-request rate change (Hz) vs.\ Overwrite under stride-12 (\textbf{bold}: highest primary success per trace). \SysZero{} beats Overwrite and A2C2-style on 15/16 traces (stride-12 beats Overwrite 16/16) and maintains $79.9$--$87.5\%$ survival above $1$\,s.}
\label{tab:app_traces}
\scriptsize
\renewcommand{\arraystretch}{0.95}
\setlength{\tabcolsep}{3pt}
\begin{tabular*}{\textwidth}{@{\extracolsep{\fill}}llrrrrrr@{}}
\toprule
\textbf{Latency Trace} & \textbf{Source} & \textbf{p50 / p95 (ms)} & \textbf{Overwrite} & \textbf{A2C2-style} & \textbf{\SysZero{} (arr.)} & \textbf{\SysZero{} ($s{=}12$)} & \textbf{Call $\Delta$} \\
\midrule
ACT (L4 Opt WS) & L4 GPU & 4.3 / 4.5 & 72.9 / 84.7 & 73.6 / 89.6 & 38.9 & \textbf{75.7} / 88.2 & $-83\%$ \\
SmolVLA (L4 Opt WS) & L4 GPU & 34.1 / 35.3 & 66.7 / 86.1 & 69.4 / 87.5 & 38.9 & \textbf{74.3} / 87.5 & $-83\%$ \\
Local compiled 120\,ms & Calib. & 119.1 / 163.2 & 60.4 / 86.1 & 63.9 / 85.4 & 55.6 & \textbf{72.2} / 86.1 & $-67\%$ \\
Diffusion Policy (L4 Opt WS) & L4 GPU & 219.7 / 220.5 & 51.4 / 77.1 & 60.4 / 86.1 & 61.8 & \textbf{70.1} / 84.0 & $-50\%$ \\
Cloud 250\,ms profile & Calib. & 269.3 / 534.8 & 60.4 / 80.6 & 53.5 / 80.6 & \textbf{64.6} & 63.9 / 83.3 & $-42\%$ \\
Cloud Wi-Fi tail + blackout & Calib. & 285.0 / 1485.4 & 35.4 / 71.5 & 31.2 / 66.7 & 36.8 & \textbf{55.6} / 81.2 & $-20\%$ \\
Edge Orin 450\,ms jitter & Calib. & 443.7 / 909.1 & 42.4 / 77.8 & 43.1 / 72.9 & 53.5 & \textbf{60.4} / 84.0 & $-14\%$ \\
OpenVLA-7B (L4 Opt WS) & L4 GPU & 494.4 / 497.0 & 47.9 / 76.4 & 43.8 / 71.5 & \textbf{55.6} & 50.7 / 79.9 & $-9\%$ \\
Qwen2.5-VL-3B (L4 Opt WS) & L4 GPU & 506.9 / 514.1 & 47.2 / 74.3 & 42.4 / 66.7 & 56.2 & \textbf{58.3} / 84.7 & $0\%$ \\
PokeBot mono-cam & Live API & 611.9 / 729.0 & 36.8 / 71.5 & 41.7 / 73.6 & \textbf{50.7} & 47.9 / 81.2 & $-7\%$ \\
750\,ms profile & Calib. & 749.8 / 1301.5 & 22.2 / 58.3 & 20.1 / 59.0 & 30.6 & \textbf{37.5} / 82.6 & $+3\%$ \\
PokeBot dual-arm & Live API & 844.8 / 1029.4 & 13.9 / 63.9 & 21.5 / 61.8 & 27.8 & \textbf{30.6} / 83.3 & $0\%$ \\
Gemini 3.5 Flash-Lite & Live API & 1152.3 / 1521.7 & 9.7 / 54.2 & 8.3 / 55.6 & \textbf{16.0} & 13.2 / 81.9 & $0\%$ \\
Gemini 3.1 Flash-Lite & Live API & 1838.6 / 3299.6 & 1.4 / 63.9 & 0.0 / 60.4 & \textbf{2.8} & \textbf{2.8} / 79.9 & $0\%$ \\
Gemini Robotics-ER 2 (min) & Live API & 2604.8 / 3312.3 & 1.4 / 61.1 & 0.7 / 54.9 & 5.6 & \textbf{6.9} / 87.5 & $-2\%$ \\
Gemini Robotics-ER 2 (low) & Live API & 3589.2 / 4686.4 & 1.4 / 56.2 & \textbf{2.8} / 56.2 & 2.1 & 2.1 / 82.6 & $-2\%$ \\
\bottomrule
\end{tabular*}

\end{table*}

\newpage
\section{Measured Latency Profiles and Full 16-Trace Replay}
\label{app:traces}

\begin{table*}[t]
\centering
\caption{Zero-shot transfer breakdown (primary success / survival, \%; 180 trials per unseen object across nominal and low friction; 90 trials for hardware drift; $120\text{M}$ cube-trained \SysZero{} vs.\ multi-object \SysZero{}-Generalist). $^\diamond$Transfer MJX VLASH-style. $^\dagger$Delay-rolled nominal-MJX TTAC-style replanning (\textbf{bold}: highest success per row).}
\label{tab:app_transfer}
\scriptsize
\renewcommand{\arraystretch}{0.95}
\setlength{\tabcolsep}{3pt}
\begin{tabular*}{\textwidth}{@{\extracolsep{\fill}}lrcccccc@{}}
\toprule
\textbf{Condition} & \textbf{Delay} & \textbf{Overwrite} & \textbf{VLASH$^\diamond$} & \textbf{A2C2-style} & \textbf{\SysZero{} (cube)} & \textbf{Generalist} & \textbf{TTAC replan$^\dagger$} \\
\midrule
4 Unseen Objects (mean) & 0\,ms & 60.1 / 94.0 & \textbf{62.6} / 93.8 & 61.8 / 94.6 & 57.6 / 95.3 & 44.6 / 98.3 & 61.8 / 92.9 \\
 & 250\,ms & 38.5 / 87.9 & 32.1 / 90.8 & 38.2 / 86.9 & 50.0 / 96.8 & 31.5 / 98.1 & \textbf{55.8} / 92.8 \\
 & 500\,ms & 27.5 / 76.8 & 22.4 / 86.4 & 29.0 / 80.1 & 40.8 / 93.3 & 30.0 / 95.3 & \textbf{48.9} / 91.0 \\
 & 1000\,ms & 7.1 / 64.6 & 7.5 / 74.2 & 9.6 / 63.1 & 19.0 / 91.4 & 8.3 / 96.0 & \textbf{28.2} / 79.0 \\
\midrule
Held-out Octagonal Prism & 0\,ms & 63.3 / 97.2 & 65.0 / 97.8 & \textbf{67.8} / 97.8 & 60.6 / 98.3 & 43.9 / 99.4 & 63.9 / 96.1 \\
 & 250\,ms & 42.2 / 91.7 & 36.7 / 93.9 & 32.8 / 92.8 & 47.2 / 98.9 & 30.0 / 98.3 & \textbf{62.8} / 95.6 \\
 & 500\,ms & 25.6 / 84.4 & 27.8 / 90.6 & 26.7 / 82.8 & 35.6 / 96.7 & 30.6 / 97.2 & \textbf{55.6} / 95.6 \\
 & 1000\,ms & 5.0 / 63.9 & 8.9 / 81.1 & 8.3 / 66.1 & 17.2 / 95.0 & 4.4 / 97.2 & \textbf{35.6} / 87.2 \\
\midrule
Hardware Drift (unmodeled) & 0\,ms & 26.7 / 98.9 & 25.6 / 98.9 & 16.7 / 98.9 & 15.6 / 97.8 & 10.0 / 98.9 & \textbf{34.4} / 98.9 \\
 & 250\,ms & 40.0 / 96.7 & 15.6 / 98.9 & 36.7 / 96.7 & \textbf{43.3} / 98.9 & 13.3 / 98.9 & 14.4 / 97.8 \\
 & 500\,ms & 37.8 / 97.8 & 3.3 / 97.8 & \textbf{38.9} / 96.7 & \textbf{38.9} / 98.9 & 11.1 / 98.9 & 8.9 / 98.9 \\
 & 1000\,ms & 15.6 / 97.8 & 3.3 / 96.7 & 21.1 / 95.6 & \textbf{23.3} / 98.9 & 6.7 / 98.9 & 7.8 / 96.7 \\
\bottomrule
\end{tabular*}

\end{table*}

To ground our synthetic latency sweeps in realistic robotics deployments, we profiled three latency layers prior to simulation replay:
\emph{(i) local transport overhead} on Apple M3 loopback, where encoding and shipping three $480{\times}640$ JPEG images adds $21.8$\,ms (WebSocket/MsgPack) to $24.1$\,ms (HTTP/JSON) p50---more than $310\times$ the bare \SysZero{} inference time ($0.070$\,ms);
\emph{(ii) compiled local GPU policies} (bfloat16 with \emph{reduce-overhead} graph compilation) on NVIDIA A100 and L4, where compilation yields $2.8\times$--$11.7\times$ speedups on smaller policies (ACT $3.8/4.3$\,ms, SmolVLA $29.3/34.1$\,ms, Diffusion Policy $94.9/219.7$\,ms p50 on A100/L4), whereas L4 memory bandwidth ($300$\,GB/s) bounds compiled 3B--7B VLA models at $494.4$--$506.9$\,ms p50 (vs.\ $146.8$--$209.1$\,ms on A100); and
\emph{(iii) six live commercial cloud endpoints} ($n{=}25$ requests after warmup), spanning $611.9$\,ms (PokeBot mono-cam, 1 cam) and $844.8$\,ms (PokeBot dual-arm, 3 cams) up to $1152.3$--$3589.2$\,ms across Gemini endpoints.

\Cref{tab:app_traces} reports the full 16-trace replay summarizing \cref{fig:decouple}(b). Three operating regimes are visible across the table:
\emph{fast local policies} ($4.3$--$219.7$\,ms), where arrival-triggered \SysZero{} can incur low-latency conservatism yet fixed stride-12 cuts slow requests by $50$--$83\%$ while attaining the highest primary success;
\emph{core edge/cloud latency} ($269$--$845$\,ms), where \SysZero{} opens leads up to $+24.3$\,pp over A2C2-style (Cloud Wi-Fi tail + blackout) and $+16.7$\,pp over Overwrite on live PokeBot dual-arm; and
\emph{beyond $1$\,s} ($1152$--$3589$\,ms), where all methods stall in task completion yet \SysZero{} preserves a $79.9$--$87.5\%$ survival floor versus $54.2$--$63.9\%$ for Overwrite and A2C2-style.

\newpage
\section{Zero-Shot Object Transfer and Hardware Drift Breakdown}
\label{app:transfer}

\Cref{tab:app_transfer} expands \cref{fig:decouple}(c) across delays. On the four unseen object geometries (tall prism, flat slab, $1.62\times$-mass eccentric cube, and held-out octagonal prism), frozen cube-trained \SysZero{} outperforms all rollout-free comparators at $250$--$1000$\,ms ($19.0\%$ vs.\ $7.1$--$9.6\%$ at $1000$\,ms; $17.2\%$ vs.\ $5.0$--$8.9\%$ on the held-out octagonal prism), while delay-rolled nominal-MJX replanning (TTAC replan$^\dagger$) leads because the simulator matches the hand actuator dynamics.

Under unmodeled hardware drift ($-35\%$ index/thumb torque, $2\times$ damping, encoder bias), the regime inverts completely: simulator rollouts (VLASH$^\diamond$ and TTAC replan$^\dagger$) drop to $3.3$--$15.6\%$ across $250$--$1000$\,ms, whereas frozen \SysZero{} sustains $98.9\%$ survival and leads at $250$--$1000$\,ms ($43.3\%$, $38.9\%$, and $23.3\%$; tying A2C2-style at $500$\,ms and trailing Overwrite at $0$\,ms). Meanwhile, multi-object \SysZero{}-Generalist reaches the highest survival across nearly every cell ($95.3$--$99.4\%$) yet sacrifices task progress ($11.1\%$ vs.\ $38.9\%$ at $500$\,ms drift), illustrating the stability--progress trade-off discussed in \cref{sec:exp_h3}.

\newpage
\section{Extended Related Work}
\label{app:related}

\textbf{Action-Chunking Foundations.}
\textbf{ACT}~\cite{zhao2023act} predicts a sequence of joint commands from a demonstration-trained policy, while \textbf{Diffusion Policy}~\cite{chi2023diffusion} samples action sequences and executes a prefix before replanning. Both establish action chunking as a standard interface for visuomotor control and motivate the timing question addressed here: how a dexterous hand should act when the next chunk is delayed, noisy, or depleted.

\textbf{Feedback in Dexterous Manipulation and Residual Control.}
Randomized simulation has produced policies that reorient objects on physical hands~\cite{openai2018inhand,handa2022dextreme}. For continuous rotation, \textbf{RMA} (Qi et al.~\cite{qi2023rotation}) infers object properties from a history of hand proprioception, while \textbf{AnyRotate}~\cite{yang2025anyrotate} uses fingertip touch to detect unstable grasps. In our decoupled setting, a delayed joint trajectory supplies the task direction and local proprioceptive feedback guides execution between arrivals without observing the object goal. \textbf{Residual RL}~\cite{johannink2019residual} likewise combines a learned correction with a nominal controller; in contrast, asynchronous action chunks can expire completely during transit or paced strides, leaving the learned executor responsible for the full joint command over $[-1,1]^{16}$ until new guidance arrives.

\end{document}